\documentclass{article}
\usepackage{iclr2027_conference,times}
\usepackage{amsmath,amssymb}
\usepackage{graphicx}
\usepackage{tikz}
\usepackage{booktabs}
\usepackage{placeins}

\usepackage{needspace}

\makeatletter
\def\@maketitle{\vbox{\hsize\textwidth
  \begin{center}
    {\Large\bfseries \@title \par}
    \vspace*{20pt}{%
      \large
      \lineskip .5em
      \begin{tabular}[t]{c}
        \@author\space
      \end{tabular}%
      \par
    }
  \end{center}
  \vskip 0.25in minus 0.1in}}
\makeatother
\renewcommand{\headrulewidth}{0pt}
\definecolor{linkblue}{rgb}{0.21,0.49,0.74}
\usepackage[breaklinks,colorlinks,allcolors=linkblue]{hyperref}
\usepackage{url}
\newcommand{\method}{StrideKV}
\title{StrideKV: Accelerating Batched Long-Context Decoding \\ via Periodic Reuse of Retrieved KV Cache}
\author{%
Bin Xiao \quad Yuanhao Guo \quad Li Yuan \quad Yonghong Tian \quad Weihao Yu$^{*}$\\
Peking University\\[0.4em]
{\small Code: \url{https://github.com/iPPLab/StrideKV}.}
}
\iclrfinalcopy
\hypersetup{pdftitle={StrideKV: Accelerating Batched Long-Context Decoding via Periodic Reuse of Retrieved KV Cache},
pdfauthor={Bin Xiao, Yuanhao Guo, Li Yuan, Yonghong Tian, Weihao Yu}}
\begin{document}
\maketitle
\begingroup
\renewcommand{\thefootnote}{\fnsymbol{footnote}}
\footnotetext[1]{Corresponding author.}
\endgroup
\begin{abstract}
Query-aware KV cache retrieval enables long-context inference by keeping the full KV cache in CPU memory and maintaining only a small GPU-resident working set of entries relevant to each query, but repeatedly selecting and loading these entries can dominate decoding time---accounting for up to 77.1\% of the decoding critical path at 60K context. We study how often retrieval needs to occur in synchronous batched decoding. A natural approach is adaptive reuse: prepare or reuse a working set and perform a correction, an immediate retrieval for the current query, only when the query changes substantially. We identify two bottlenecks when such adaptive schemes run in large synchronous batches of distinct requests: first, misaligned per-request corrections amplify the batch-level correction rate rapidly with batch size (from 13.98\% at $B=1$ to 83.50\% at $B=32$ at 15K context in a ShadowKV-based adaptive port, and from 15.87\% to 88.97\% at 60K context in FreeKV); second, in FreeKV, speculative recall overlap with model computation collapses from 71.50\% at $B=1$ to 3.60\% at $B=32$, exposing 96.40\% of recall on the critical path. Meanwhile, queries at adjacent steps select largely overlapping tokens, and retrieving only every other step yields the same top-1 token as per-step retrieval at 99.4\% of decoding steps. Motivated by these findings, we introduce \method, which retrieves relevant KV entries only once every $s$ decoding steps on a fixed schedule shared across the entire batch. On retrieval steps, entries are selected using the current query; on intervening steps, all requests reuse the GPU-resident working set simultaneously, eliminating selection, CPU-to-GPU transfer, and cross-request synchronization stalls. Across four models on 128K RULER and on LongBench v2, \method\ ($s=2$) preserves accuracy close to ShadowKV (within 0.60 percentage points on average on RULER and 0.34 points on LongBench v2), while improving decoding throughput on an A100 GPU by 34.4--66.0\% over ShadowKV across 60K--244K contexts and outperforming same-backend adaptations of LServe, TokenSelect, RefreshKV, and FreeKV by 4.5--26.2$\times$ at 60K ($B=48$).
\end{abstract}
\section{Introduction}
\label{sec:introduction}

\begin{figure}[!tbp]
\noindent
\begin{minipage}[t]{.49\linewidth}
\vspace{0pt}
\centering
{\sffamily\footnotesize\bfseries (a) Correction frequency\par}
\smallskip
\includegraphics[width=\linewidth]{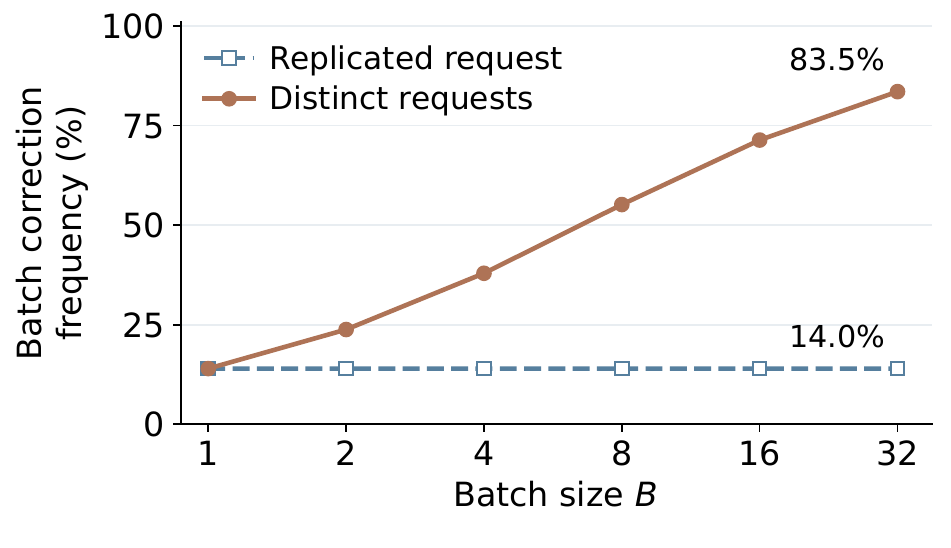}
\end{minipage}\hfill
\begin{minipage}[t]{.49\linewidth}
\vspace{0pt}
\centering
{\sffamily\footnotesize\bfseries (b) Distinct-request throughput\par}
\smallskip
\includegraphics[width=\linewidth]{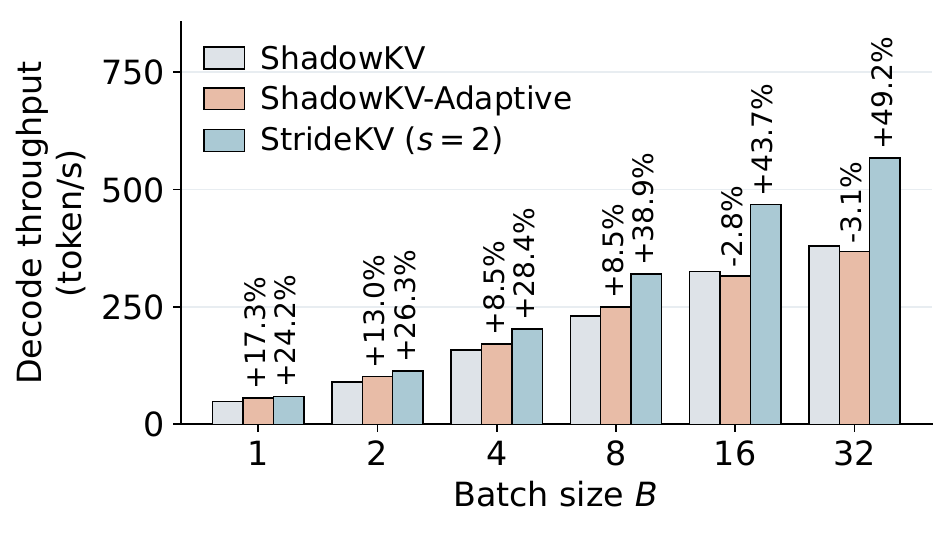}
\end{minipage}
\vspace{-5mm}
\caption{\textbf{Adaptive correction under batched decoding.} ShadowKV-Adaptive is a FreeKV-inspired adaptive variant of ShadowKV that performs a correction, an immediate retrieval for the current query, when query similarity falls below $\gamma=0.8$. \textbf{(a) Batch-level correction frequency.} A batch-level correction occurs when at least one request in the batch requires correction at a given layer and decoding step. \textbf{Replicated request} batches contain copies of one example, an idealized setting; \textbf{Distinct requests} batches contain different examples, as in practical serving. \textbf{(b) Decoding throughput with distinct requests.} StrideKV (ours, $s=2$) retrieves historical KV entries once every two decoding steps on a schedule shared across the batch. Labels give percentage changes relative to ShadowKV at the same batch size; values appear in Table~\ref{tab:throughput} (Appendix~\ref{app:paired_throughput}). All measurements use Llama-3-8B-1M on an A100, with a context length of 15,360 tokens and a retrieval budget of 2,048.}
\label{fig:correction_rates}
\vspace{-5mm}
\end{figure}

Long-context language models enable applications such as document question answering, multi-document summarization, and extended conversations. Serving them efficiently, however, is limited by the key--value (KV) cache, which grows linearly with both context length and the number of concurrent requests. Two complementary techniques address this problem: sparse attention lets each decoding step attend to only a small subset of historical tokens, and KV offloading stores the full KV cache in CPU memory, which is far larger than GPU memory. Combined, they allow the GPU to hold only a small \emph{working set} of KV entries relevant to the current step, rather than the entire KV cache, enabling longer contexts and larger batches \citep{tang2024quest,lee2024infinigen,sun2025shadowkv}.

Maintaining this working set also incurs a substantial cost. We use \emph{retrieval} to denote two operations: \emph{selection} identifies historical KV entries relevant to the current query, and \emph{loading} transfers the required CPU-resident entries to the GPU. Even when sparse attention limits the number of tokens used in computation, repeating selection and loading at every step dominates decoding time---accounting for 68.3--77.1\% of the decoding critical path at 60K context across batch sizes $B=8$--$32$. This raises a systems scheduling question for retrieval-based KV offloading: \emph{how should working-set refreshes be scheduled across decoding steps in large synchronous batches?}

A natural answer is adaptive reuse: reuse or speculatively prepare the working set and perform a \emph{correction}, an immediate retrieval for the current query, only when the query changes substantially. FreeKV \citep{liu2026freekv} follows this idea, combining speculative retrieval with query-dependent corrections, optimized data layouts, and streamed transfers. We find, however, that request-dependent adaptive schemes run into two bottlenecks in synchronous batched decoding of distinct requests. First, because requests in a batch execute in lockstep, whenever any single request needs a correction at a given layer and step, the entire batch must wait for it. Since distinct requests trigger corrections at unaligned layers and steps, the batch-level correction rate rises sharply with batch size: from 13.98\% at $B=1$ to 83.50\% at $B=32$ at 15K context in our ShadowKV-based adaptive port (Figure~\ref{fig:correction_rates}), and from 15.87\% to 88.97\% at 60K context in the full FreeKV system. Second, direct CUDA profiling of FreeKV shows that speculative recall overlap with model computation collapses from 71.50\% at $B=1$ to 3.60\% at $B=32$, exposing 96.40\% of recall outside model computation while correction-time KV reselection climbs to 107.71\,ms/step. As a result, adaptive reuse loses its throughput advantage in large distinct-request batches.

At the same time, we find that the retrieved entries change slowly across decoding steps. When generating an answer, consecutive tokens often rely on the same parts of the context, so queries at adjacent steps select largely overlapping tokens. Moreover, when retrieval is performed only every other step, the model predicts the same top-1 token as with per-step retrieval at 99.4\% of decoding steps, and free-running generation preserves task accuracy. A recently retrieved working set therefore remains useful for the next few steps, even as the query changes.

Based on these observations, we introduce \method, which retrieves KV entries only once every $s$ decoding steps, with all requests in the batch following the same schedule. The schedule fixes \emph{when} retrieval occurs, while the current query still determines \emph{which} entries are selected at each retrieval step. In the steps between retrievals, all requests simultaneously reuse the working set already on the GPU, skipping both selection and CPU-to-GPU transfer while attention and the FFN continue at every step. Because the schedule is shared across the batch, no request triggers unaligned retrieval on reuse steps, avoiding both cross-request synchronization stalls and speculative-overlap contention; unlike adaptive retrieval, its speedup over ShadowKV grows with batch size (Figure~\ref{fig:correction_rates}(b)).

We implement \method\ on top of ShadowKV \citep{sun2025shadowkv} and evaluate its throughput and long-context accuracy. With the default $s=2$, \method\ improves decoding throughput over ShadowKV by 34.4--66.0\% on Llama-3-8B-1M and GLM-4-9B-1M across 60K--244K contexts on an A100 GPU. Across four models (Llama-3-8B-1M, GLM-4-9B-1M, Llama-3.1-8B, and Qwen2-7B-Instruct) on 128K RULER and on LongBench v2 \citep{bai2025longbench2}, \method\ preserves accuracy within 0.60 percentage points of ShadowKV on average on RULER and within 0.34 points on LongBench v2. Furthermore, in controlled comparisons at 60K ($B=48$) on Llama-3-8B-1M, \method\ achieves both higher 128K RULER accuracy (86.05\%) and 4.5--26.2$\times$ higher decoding throughput than same-backend adaptations of LServe, TokenSelect, and RefreshKV as well as FreeKV.

Our contributions are:
\begin{itemize}
\item We characterize the systems bottlenecks of KV retrieval and adaptive reuse in synchronous batched decoding with CPU offloading, showing that retrieval dominates the 60K decoding critical path (up to 77.1\%) and that request-dependent adaptive schemes suffer from both batch-level correction amplification (up to 83.5\% in ShadowKV-Adaptive and 88.97\% in FreeKV) and speculative recall overlap collapse (71.50\% down to 3.60\% in FreeKV).
\item We propose \method, a batch-synchronized periodic retrieval schedule that reuses the GPU-resident working set between retrievals, eliminating selection, CPU-to-GPU transfer, and cross-request synchronization stalls on reuse steps.
\item We evaluate \method\ across four models on 128K RULER, LongBench v2, multi-length batched throughput (60K--244K), stride ablations, and controlled comparisons against LServe, TokenSelect, RefreshKV, and FreeKV, demonstrating substantial batched speedups while maintaining accuracy close to per-step retrieval.
\end{itemize}
\section{Related Work}
\label{sec:related}

\paragraph{Long-context inference and KV cache memory.}
The KV cache of long-context models \citep{grattafiori2024llama3,glm2024chatglm,yang2024qwen2} grows with both context length and batch size, and several lines of work reduce its footprint or access cost. PagedAttention manages KV memory in fixed-size blocks to serve larger batches \citep{kwon2023vllm}; IO-aware kernels reduce the memory traffic of exact attention \citep{dao2022flashattention,dao2024flashattention2}; grouped-query attention shares KV heads across query heads \citep{ainslie2023gqa}; and quantization stores KV states at low precision \citep{liu2024kivi,hooper2024kvquant}. FlexGen offloads weights and KV states to CPU memory and disk to raise batched throughput on a single GPU \citep{sheng2023flexgen}. Benchmarks such as LongBench, LongBench v2, InfiniteBench, and RULER measure whether such approximations preserve long-context ability \citep{bai2024longbench,bai2025longbench2,zhang2024infinitebench,hsieh2024ruler}. These techniques are largely complementary to how often a retrieval-based method retrieves its working set.

\paragraph{Sparse attention and KV eviction.}
Early sparse Transformers restrict each token to fixed local, strided, or global patterns \citep{child2019sparse,beltagy2020longformer,zaheer2020bigbird}. KV eviction methods retain selected historical information and discard the rest: heavy hitters and recent tokens in H$_2$O, attention sinks in StreamingLLM, pivotal tokens whose importance persists over time in Scissorhands, head-specific policies in FastGen, observation-window voting in SnapKV, and layer-dependent budgets in PyramidKV \citep{zhang2023h2o,xiao2024streamingllm,liu2023scissorhands,ge2024fastgen,li2024snapkv,cai2024pyramidkv}. DuoAttention keeps the full cache only for retrieval heads and a streaming cache for the remaining heads \citep{xiao2025duoattention}, while NSA trains hardware-aligned sparse attention natively \citep{yuan2025nsa}. Because evicted states cannot be recovered, later queries that need them lose access; retrieval methods instead keep the full history accessible.

\paragraph{Query-aware KV retrieval and offloading.}
Retrieval methods preserve access to a larger history and select a working set for each computation. Quest scores pages using the current query and per-page key summaries \citep{tang2024quest}; InfLLM and ArkVale organize the history into blocks or pages with compact representatives, and ArkVale recalls evicted pages from CPU memory \citep{xiao2024infllm,chen2024arkvale}; Loki and SparQ approximate attention scores using low-rank keys or a subset of query components \citep{singhania2024loki,ribar2024sparq}. RetrievalAttention, PQCache, and MagicPIG keep KV states in CPU memory and locate relevant entries through approximate nearest-neighbor search, product quantization, or locality-sensitive hashing \citep{liu2025retrievalattention,zhang2025pqcache,chen2025magicpig}. InfiniGen prefetches important KV states, and ShadowKV reconstructs selected keys while fetching offloaded values \citep{lee2024infinigen,sun2025shadowkv}. FreeKV combines speculative recall, query-dependent correction, hybrid layouts, and streamed transfers \citep{liu2026freekv}; DualDecoder predicts future retrieval needs within a ShadowKV-based prefetching system \citep{liang2026dualdecoder}. These methods mainly improve \emph{how} each retrieval is performed. We inherit ShadowKV's representation and cache-hit reuse, and study how periodic reuse of the retrieved KV working set reduces repeated retrieval and its associated maintenance.

\paragraph{Reusing selection across time or layers.}
Scissorhands observes that important tokens tend to remain important across generation steps \citep{liu2023scissorhands}, and several methods exploit such stability to amortize selection. LServe reuses query-aware page selection over a predefined chunk of decoding steps \citep{yang2025lserve}. It keeps the entire quantized KV cache in GPU memory, so this reuse saves page-selector computation in a GPU-resident setting, whereas StrideKV targets KV offloading, where each retrieval round also transfers selected entries from CPU memory. Moreover, LServe separates streaming heads (using fixed sink and local pages) from retrieval heads (selecting historical pages on refresh steps); because the fused attention kernel requires retrieval-head page selections before executing and the layer waits for both head groups before advancing, retrieval-head work can still limit layer throughput. RefreshKV updates a compact cache using intermittent full-context attention during long-form generation \citep{xu2025refreshkv}, and TokenSelect's selection cache uses query similarity to reuse indices and skip the selector itself \citep{wu2025tokenselect}. When such query-similarity triggers are applied to a batch of distinct requests, however, requests ready to reuse must wait for outstanding retrievals before the batch can advance, causing synchronization stalls to grow with batch size. Across layers, TidalDecode reuses selected positions from a few token-selection layers \citep{yang2025tidaldecode}, and OmniKV reuses the context selected by a small set of filter layers for subsequent layers \citep{hao2025omnikv}. These works distinguish selecting \emph{which} states to attend to from choosing \emph{when} to update that selection. StrideKV fixes when to perform a new round of retrieval across the entire batch, retains query-dependent selection on retrieval steps, and reuses the retrieved KV working set between them so that every reuse step skips both selection and CPU-to-GPU loading. We compare StrideKV against ShadowKV-Adaptive, controlled same-backend adaptations of LServe, TokenSelect, and RefreshKV, and FreeKV, isolating how retrieval schedules behave in large-batch CPU-offloaded decoding. Because the schedule only determines when retrieval occurs, it is complementary to techniques that change how each retrieval is performed.
\section{Understanding Retrieval in Batched Decoding}
\label{sec:observations}

\subsection{Retrieval dominates decoding time}
\label{sec:reuse_motivation}
\begin{figure}[!t]
\centering
\includegraphics[width=.48\linewidth]{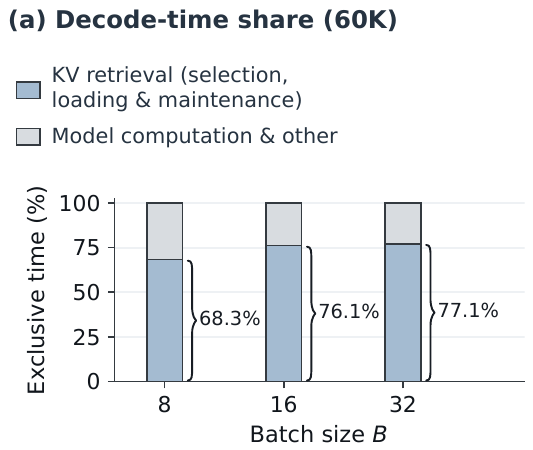}
\includegraphics[width=.48\linewidth]{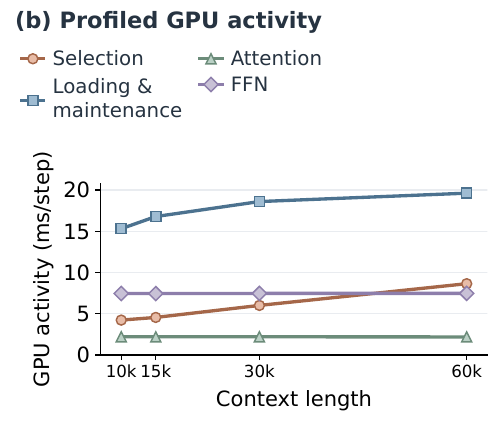}
\vspace{-5mm}
\caption{\textbf{Retrieval cost of ShadowKV across batch sizes and context lengths.} Both panels profile ShadowKV, which retrieves at every decoding step, with Llama-3-8B-1M on an A100, using a retrieval budget of 2,048 tokens and averaging over 50 decoding steps. \textbf{(a)} Exclusive share of the decoding critical path spent in historical KV retrieval (selection, loading, and maintenance) versus remaining model computation and other overhead, at a context length of 60K (61,440 tokens). \textbf{(b)} Per-step GPU time spent in each component as the context length grows from 10K to 60K, with $B=8$.}
\label{fig:cost_events}
\end{figure}

ShadowKV reduces GPU memory use through CPU offloading \citep{sun2025shadowkv}. At each decoding step, it selects historical KV entries relevant to the current query and makes the selected states available on the GPU, followed by attention and subsequent model computation. We profile ShadowKV at a 60K context length (61,440 tokens) to measure the cost of retrieval at long contexts. Figure~\ref{fig:cost_events}(a) decomposes 50 decoding steps into disjoint intervals on the dependency-critical path. Historical KV selection, loading, and associated cache maintenance account for 68.3\%, 76.1\%, and 77.1\% of the decoding critical path at $B=8,16,32$, respectively, leaving only 31.7\%, 23.9\%, and 22.9\% for all remaining model computation and other overhead. Even at a shorter 15K context (15,360 tokens), retrieval already accounts for 61.5\%--75.0\% of decode time across $B=8$--$32$ (with attention itself taking only 5.9\%--9.8\%), confirming that retrieval dominates decoding time across context lengths and grows even heavier at 60K.

A fixed retrieval budget bounds the historical set used by attention, while the FFN processes the current token. As context grows, selection examines more historical candidates without a proportional increase in attention or FFN work. At fixed $B=8$ and budget 2,048, selection activity rises from 4.21 to 8.63\,ms per step as context grows from 10K to 60K; attention remains within 2.17--2.19\,ms and FFN within 7.43--7.46\,ms (Figure~\ref{fig:cost_events}(b)).

\subsection{Distinct requests amplify batch-level correction frequency}
\label{sec:batch_effect}

To reduce this cost, FreeKV exploits similarity between consecutive queries to overlap retrieval with model computation \citep{liu2026freekv}. For KV heads that do not require correction, the current query attends to entries prepared at the previous step, while retrieval based on the current query prepares entries for the next step. When query similarity falls below a threshold, the affected heads retrieve the current selection before attention.

To examine this schedule in batched decoding, we incorporate FreeKV-inspired speculative retrieval and query-dependent correction into the ShadowKV backend. We refer to this implementation as \textbf{ShadowKV-Adaptive}.

For experimental evaluation, FreeKV forms batches by replicating a single input. This batch construction represents a highly idealized experimental setting. Because the replicas have identical inputs, their corrections tend to occur at the same layers and decoding steps. Such batches of identical requests are rare in practical inference services, where batches typically contain distinct requests with different correction timings. In synchronous batched execution, attention at the current layer must wait for the required corrections to finish. Requests that need no correction therefore cannot independently advance past this dependency.

Let $p$ denote the probability that a single request requires correction at a given decoding step and layer, and let $q_B$ denote the probability that at least one request in a batch of size $B$ requires correction at that step and layer. Assuming independent correction events across requests, each with probability $p$,
\begin{equation}
q_B=1-(1-p)^B.
\label{eq:independence}
\end{equation}
For $p=0.1$, $q_{32}=96.6\%$. Replicas with identical events instead have $q_B=p$.

We measure ShadowKV-Adaptive on 32 QA2 requests at $B\in\{1,2,4,8,16,32\}$. We use $\gamma=0.8$, a context length of 15,360 tokens, and a retrieval budget of 2,048. Figure~\ref{fig:correction_rates}(a) shows that replicated-request correction frequency remains near 13.98\%, whereas distinct-request correction frequency increases from 13.98\% at $B=1$ to 83.50\% at $B=32$. Thus, as distinct-request batches grow, even a low per-request correction rate can lead to frequent batch-level corrections.

\subsection{Adaptive throughput gains diminish with batch size}
\label{sec:batch_throughput}

To determine whether the increased correction frequency translates into a performance cost, we compare the decoding throughput of ShadowKV-Adaptive and ShadowKV on distinct-request batches. Figure~\ref{fig:correction_rates}(b) reports throughput across batch sizes, with percentage changes relative to ShadowKV. ShadowKV-Adaptive improves throughput over ShadowKV by 17.31\% at $B=1$, demonstrating a benefit from speculative retrieval and overlap in the single-request setting. However, this advantage diminishes as distinct-request batches grow: the gain decreases to 13.02\% at $B=2$ and approximately 8.5\% at $B=4$ and $B=8$, then becomes negative at $B=16$ ($-2.83\%$) and $B=32$ ($-3.14\%$). Together with Figure~\ref{fig:correction_rates}(a), these results show that sparse request-level corrections do not translate into a sustained throughput advantage for ShadowKV-Adaptive in larger synchronous batches.

\paragraph{Verification on FreeKV.}
To confirm that these bottlenecks are not artifacts of ShadowKV-Adaptive, we directly profile the full FreeKV system \citep{liu2026freekv} on the same 80\,GB A100 GPU with Llama-3-8B-1M at 60K context (61,440 input tokens per request), a 2,048-token dynamic KV retrieval budget, and distinct-request batches over 50 decoding steps after 8 warmup steps (median of three runs with separate CUDA traces). Table~\ref{tab:freekv_profile} summarizes the resulting latencies and overlap behavior. Although only approximately 3--4\% of eligible KV-head positions trigger a correction, the fraction of layer--step pairs with at least one correction in the batch climbs from 15.87\% at $B=1$ to 88.97\% at $B=32$. At the same time, the share of speculative recall overlapping with model computation collapses from 71.50\% at $B=1$ to 3.60\% at $B=32$, leaving 96.40\% of speculative recall exposed outside model computation while correction-time KV reselection rises from 1.62 to 107.71\,ms/step. Thus, both batch-level correction amplification and recall-overlap collapse occur directly in FreeKV.

\begin{table}[!t]
\centering\small
\caption{\textbf{Correction overhead and speculative recall overlap in FreeKV.} Measured on Llama-3-8B-1M (60K context, 2,048-token retrieval budget, distinct requests, single 80\,GB A100, median of three 50-step runs with CUDA traces).}
\label{tab:freekv_profile}
\setlength{\tabcolsep}{6pt}
\begin{tabular}{rrrr}
\toprule
Batch size $B$ & Decoding latency & KV reselection during & Speculative recall \\
 & (ms/step) & correction (ms/step) & overlapping compute (\%) \\
\midrule
1 & 22.11 & 1.62 & 71.50 \\
8 & 66.51 & 7.47 & 40.29 \\
16 & 181.24 & 43.78 & 13.35 \\
32 & 419.28 & 107.71 & 3.60 \\
\bottomrule
\end{tabular}
\end{table}

\subsection{Retrieved working sets change slowly}
\label{sec:overlap}

\paragraph{Neighboring queries select overlapping token sets.}
Consecutive generated tokens can depend on the same portions of a long context. Let $\mathcal A_t$ be the complete set of token positions selected for attention by one KV head at decoding step $t$. We measure retention at lag $\Delta$ as
\begin{equation}
 \rho_{t,\Delta}=\frac{|\mathcal A_t\cap\mathcal A_{t+\Delta}|}{|\mathcal A_t|}.
 \label{eq:retention}
\end{equation}
This is the fraction of positions selected at step $t$ that remain selected at step $t+\Delta$. Across 32 requests, 32 layers, 8 KV heads, and 50 anchor steps, we average within each request and then weight requests equally. Adjacent queries retain 79.11\% of selected positions on average; retention remains above 71\% at a four-step lag (Table~\ref{tab:overlap}). This persistence suggests an opportunity to reuse a previously retrieved working set across nearby steps.

\begin{table}[!t]
\centering\small
\begin{minipage}[t]{.48\linewidth}
\centering
\caption{\textbf{Selected-token retention across decoding steps.} Mean retention of the complete selected token set, averaged within each request and then equally across the 32 requests.}
\label{tab:overlap}
\footnotesize
\setlength{\tabcolsep}{3pt}
\renewcommand{\arraystretch}{1.5}
\begin{tabular}{lrrrr}
\toprule
Lag $\Delta$ (steps) & 1 & 2 & 3 & 4\\
\midrule
Retention (\%) & 79.11 & 75.09 & 72.94 & 71.27\\
\bottomrule
\end{tabular}
\end{minipage}\hfill
\begin{minipage}[t]{.48\linewidth}
\centering
\caption{\textbf{Fixed-reuse fidelity on QA2 under a common token prefix.} The 32 requests contain 1,856 valid prediction positions. KL and TV are request-balanced means.}
\label{tab:prediction_fidelity}
\footnotesize
\setlength{\tabcolsep}{3pt}
\begin{tabular}{lrrr}
\toprule
Policy & Top-1 (\%) & KL & TV\\
\midrule
Fixed $s=2$ & 99.41 & 0.00147 & 0.00831\\
Fixed $s=3$ & 99.25 & 0.00292 & 0.01137\\
\bottomrule
\end{tabular}
\end{minipage}
\end{table}

\paragraph{Short reuse intervals introduce small prediction discrepancies.}
\label{sec:quality_results}
High selected-token overlap alone does not establish prediction fidelity. We compare per-step retrieval, which serves as the reference, with retrieving only once every $s$ decoding steps and reusing the retrieved working set in between, for $s=2$ and $s=3$, on 32 QA2 requests. All settings consume the same reference-generated token prefix while their hidden and KV states evolve independently, so reuse errors can accumulate (Appendix~\ref{app:fidelity}). Table~\ref{tab:prediction_fidelity} reports top-1 agreement, KL divergence, and total variation (TV) relative to the reference.

The small mean discrepancies support short reuse intervals in this cohort, while their increase at $s=3$ identifies the cost of longer reuse. We also evaluate free-running greedy generation (where each policy conditions on its own generated tokens rather than a shared prefix) on the same 32 QA2 requests over up to 58 decoding steps (Appendix~\ref{app:fidelity}): \method\ ($s=2$) matches ShadowKV token-for-token on 21/32 requests (65.62\%) and answers 22/32 QA2 questions correctly versus 21/32 for ShadowKV (receiving identical task scores on 31/32 requests), indicating that occasional token-level differences rarely translate into task-level degradation. Section~\ref{sec:task_accuracy} evaluates task accuracy under free generation.

Together, these observations point to a batch-friendly alternative to request-specific correction. Retrieval dominates decoding time, request-specific corrections do not align across distinct requests in a synchronous batch, and a recently retrieved working set remains useful for the next few steps. Section~\ref{sec:method} builds \method\ on these observations.
\FloatBarrier
\section{StrideKV}
\label{sec:method}

\subsection{Periodic retrieval and GPU-resident reuse}
\label{sec:periodic_retrieval}

\begin{figure}[!t]
\centering
\includegraphics[width=0.9\linewidth]{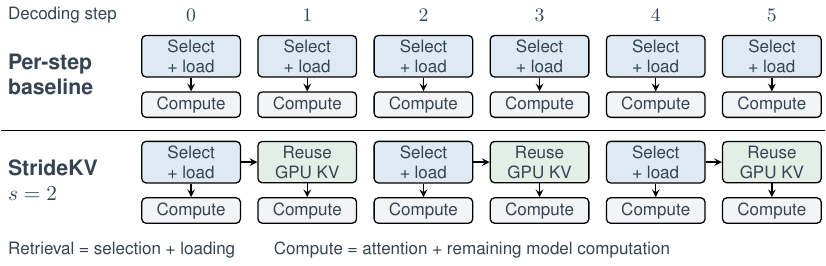}
\vspace{-2mm}
\caption{\textbf{StrideKV retrieves periodically and reuses the resulting KV states on the GPU.} Each column is a decoding step. The per-step baseline (ShadowKV) retrieves at every step. With $s=2$, StrideKV retrieves at steps $0,2,4,\ldots$ and reuses the selected positions and their GPU-resident KV states at the intervening steps, skipping both selection and loading. All requests in a batch follow the same schedule, so no request retrieves on reuse steps.}
\label{fig:method}
\end{figure}

The per-step baseline retrieves a working set for every generated token, executing both selection and loading. \method\ instead retrieves once every $s$ steps and retains the resulting working set on the GPU between retrievals (Figure~\ref{fig:method}). Our implementation builds on ShadowKV \citep{sun2025shadowkv}.

\paragraph{Working-set update.}
Let $t$ be a zero-based decoding step and $\mathcal W_t$ the retrieved historical working set at one attention layer, including both selected token positions and their key and value states stored in GPU memory. For stride $s\geq1$,
\begin{equation}
 \mathcal W_t=
 \begin{cases}
 \operatorname{Retrieve}(q_t),&t\bmod s=0,\\
 \mathcal W_{t-1},&\text{otherwise},
 \end{cases}
 \label{eq:stride}
\end{equation}
where $q_t$ is the current query. The operator $\operatorname{Retrieve}$ performs selection and loading, returning historical KV states on the GPU; selected entries already available there can be retained. Step $t=0$ initializes $\mathcal W_0$. On reuse steps, $\mathcal W_t=\mathcal W_{t-1}$ retains both positions and states, so \emph{neither historical selection nor historical loading is performed}.

\paragraph{A shared retrieval clock.}
Every request follows the same stride: $s=2$ alternates retrieval and reuse, while $s=3$ follows each retrieval with two reuse steps. This alignment creates common reuse steps at which no request performs historical retrieval. Figure~\ref{fig:stridekv_execution_schedule}(b) in Appendix~\ref{app:stridekv_execution_schedule} illustrates this alignment across requests.

\paragraph{Per-token computation.}
We divide the KV cache used for attention into two sets: the \emph{retrieved working set} $\mathcal W_t$, which stores KV entries selected from the historical context and loaded onto the GPU, and the \emph{recent set} $\mathcal R_t$, which accumulates KV entries appended during the current generation. At each decoding step, the model first computes the current query and appends the current token's KV entries to the recent set. Following the shared retrieval schedule, it then either updates the retrieved working set by selecting and loading historical KV entries or reuses the existing working set. The model performs attention over both sets, followed by the remaining model computation, including the FFN. Figure~\ref{fig:stridekv_execution_schedule}(a) in Appendix~\ref{app:stridekv_execution_schedule} illustrates this execution flow.

\subsection{Retrieval cost and the stride tradeoff}
\label{sec:stride_cost}

Over $T$ decoding steps, each layer performs $\lceil T/s\rceil$ retrieval rounds instead of $T$. Every skipped round eliminates both historical selection and loading, while mandatory per-token operations still run $T$ times.

Let $f$ be the fraction of baseline decoding time attributable to historical selection, loading, and associated cache maintenance skipped on reuse steps. All mandatory operations, including new-token KV appends, belong to the remaining fraction $1-f$. With unchanged per-retrieval and per-step computation costs in a serial-cost model, the asymptotic ideal speedup is
\begin{equation}
 S_{\rm ideal}(s)=\bigl[(1-f)+f/s\bigr]^{-1}.
 \label{eq:amdahl}
\end{equation}
This model links the historical retrieval shares measured in Section~\ref{sec:reuse_motivation} to the opportunity for periodic reuse. Actual gains also depend on execution overhead, cache hits, and overlap. Increasing $s$ makes the historical selection at most $s-1$ steps old, trading fewer retrievals for potentially greater prediction error. Setting $s=1$ recovers per-step retrieval. We use $s=2$ by default and compare $s=1,2,3$ in the accuracy and throughput ablations.

\section{Experiments}
\label{sec:experiments}
We evaluate \method\ in terms of task accuracy, decoding throughput, controlled comparisons against prior reuse schedules and FreeKV, and an ablation of the retrieval stride. Detailed settings, including model checkpoints, context lengths, retrieval budgets, and the FreeKV configuration, appear in Appendix~\ref{app:main_setup}.
\subsection{Accuracy evaluation}
\label{sec:task_accuracy}

We evaluate accuracy on ten tasks from RULER \citep{hsieh2024ruler} at 128K context across four models: Llama-3-8B-1M, GLM-4-9B-1M, Llama-3.1-8B, and Qwen2-7B-Instruct \citep{yang2024qwen2} (using $4\times$ YaRN \citep{peng2024yarn} to extend its 32K pretraining context to 128K). Table~\ref{tab:ruler_accuracy} reports task scores and their averages, comparing full attention, FreeKV, ShadowKV, and \method\ with the default stride $s=2$. Full-attention results for the first three models are taken from the ShadowKV paper \citep{sun2025shadowkv}, while Qwen2-7B-Instruct (full attention, ShadowKV, and \method) is evaluated under the same 128K greedy protocol (96 examples per task, $B=1$, with a 2,048-token retrieval budget for the sparse methods). The sparse results use actual CPU offloading: ShadowKV, FreeKV, and \method\ store offloaded KV entries in CPU memory and transfer required entries to the GPU on demand, rather than emulating CPU storage in GPU memory.

\begin{table}[!t]
\centering
\caption{\textbf{RULER accuracy at 128K context.} Scores are reported as percentages, and Avg. denotes the average across the ten tasks. StrideKV uses $s=2$. Qwen2-7B-Instruct uses $4\times$ YaRN context extension from 32K to 128K.}
\label{tab:ruler_accuracy}
\begingroup
\footnotesize
\setlength{\tabcolsep}{2.2pt}
\renewcommand{\arraystretch}{1.04}
\begin{tabular}{@{}l*{11}{r}@{}}
\toprule
Method & S1 & S2 & MK1 & MK2 & MQ & MV & QA-1 & QA-2 & VT & FWE & Avg.\\
\midrule
\multicolumn{12}{@{}l}{\textit{Llama-3-8B-1M}}\\
Full attention & 100.00 & 100.00 & 98.96 & 98.96 & 98.96 & 95.57 & 75.00 & 48.96 & 78.54 & 71.85 & 86.68\\
FreeKV & 100.00 & 97.92 & 93.75 & 62.50 & 87.50 & 75.26 & 69.79 & 44.79 & 80.00 & 72.22 & 78.37\\
ShadowKV & 100.00 & 100.00 & 100.00 & 97.92 & 98.70 & 93.23 & 69.79 & 51.04 & 76.04 & 70.83 & 85.76\\
StrideKV ($s=2$) & 100.00 & 100.00 & 100.00 & 96.88 & 97.66 & 92.19 & 70.83 & 52.08 & 75.83 & 75.00 & 86.05\\
\midrule
\multicolumn{12}{@{}l}{\textit{GLM-4-9B-1M}}\\
Full attention & 100.00 & 100.00 & 94.79 & 87.50 & 99.74 & 93.75 & 67.71 & 55.21 & 97.29 & 72.22 & 86.82\\
FreeKV & 100.00 & 94.79 & 86.46 & 58.33 & 96.61 & 72.14 & 58.33 & 53.13 & 96.46 & 76.04 & 79.23\\
ShadowKV & 100.00 & 100.00 & 94.79 & 85.42 & 99.74 & 89.84 & 66.67 & 56.25 & 97.92 & 71.18 & 86.18\\
StrideKV ($s=2$) & 100.00 & 100.00 & 94.79 & 84.38 & 99.74 & 88.54 & 65.63 & 55.21 & 97.08 & 68.40 & 85.38\\
\midrule
\multicolumn{12}{@{}l}{\textit{Llama-3.1-8B}}\\
Full attention & 100.00 & 100.00 & 98.96 & 91.67 & 98.96 & 95.31 & 82.29 & 47.92 & 68.96 & 71.18 & 85.53\\
FreeKV & 100.00 & 98.96 & 94.79 & 38.54 & 91.15 & 58.85 & 75.00 & 44.79 & 66.67 & 66.32 & 73.51\\
ShadowKV & 100.00 & 98.96 & 96.88 & 73.96 & 96.35 & 93.49 & 81.25 & 51.04 & 63.96 & 63.54 & 81.94\\
StrideKV ($s=2$) & 100.00 & 98.96 & 96.88 & 66.67 & 96.88 & 90.89 & 81.25 & 48.96 & 62.71 & 61.81 & 80.50\\
\midrule
\multicolumn{12}{@{}l}{\textit{Qwen2-7B-Instruct ($4\times$ YaRN)}}\\
Full attention & 100.00 & 97.92 & 89.58 & 40.63 & 72.66 & 63.80 & 58.33 & 36.46 & 35.83 & 79.51 & 67.47\\
ShadowKV & 100.00 & 96.88 & 86.46 & 28.13 & 69.79 & 59.11 & 52.08 & 33.33 & 39.79 & 64.58 & 63.02\\
StrideKV ($s=2$) & 100.00 & 96.88 & 84.38 & 28.13 & 71.88 & 59.38 & 51.04 & 33.33 & 37.71 & 63.19 & 62.59\\
\bottomrule
\end{tabular}
\endgroup
\end{table}

As shown in Table~\ref{tab:ruler_accuracy}, StrideKV preserves accuracy close to that of ShadowKV across all four models while halving the frequency of historical KV retrieval. With the default stride $s=2$, the average score changes by $+0.29$, $-0.80$, $-1.44$, and $-0.43$ percentage points across Llama-3-8B-1M, GLM-4-9B-1M, Llama-3.1-8B, and Qwen2-7B-Instruct, corresponding to a mean decrease of only $0.60$ points. On Llama-3-8B-1M, StrideKV reaches $86.05$, slightly above ShadowKV's $85.76$ and close to full attention's $86.68$. On Qwen2-7B-Instruct, where lower absolute scores across all methods (including $67.47$ for full attention) reflect $4\times$ YaRN extrapolation from 32K to 128K, StrideKV stays within $0.43$ points of ShadowKV on average and within $2.1$ points on every task.

Under the evaluated configurations with actual CPU offloading, StrideKV also achieves higher average scores than FreeKV on all three native 128K+ models (Llama-3-8B-1M, GLM-4-9B-1M, and Llama-3.1-8B), by $7.68$, $6.15$, and $6.99$ percentage points, respectively.

\paragraph{Evaluation on LongBench v2.}
To verify accuracy beyond synthetic retrieval benchmarks, we also evaluate Llama-3-8B-1M on LongBench v2 \citep{bai2025longbench2}. We test all 297 of 503 examples whose complete prompts fit within the evaluation limit without truncation, using greedy decoding at $B=1$ and a maximum of 128 generated tokens, where sparse historical KV retrieval is active on every example (shorter-prompt benchmarks fall back to dense attention in both ShadowKV and StrideKV). As reported in Table~\ref{tab:longbench_v2}, StrideKV ($s=2$) achieves 27.27\% (81/297), differing from ShadowKV by a single example ($-0.34$ percentage points) and from full attention and FreeKV by two examples ($-0.68$ percentage points). Simple periodic reuse thus maintains competitive accuracy across both synthetic and realistic long-context tasks.

\begin{table}[!t]
\centering\small
\caption{\textbf{LongBench v2 accuracy on Llama-3-8B-1M.} Evaluated on the 297 of 503 examples whose complete prompts fit without truncation (greedy decoding, $B=1$, max 128 output tokens).}
\label{tab:longbench_v2}
\setlength{\tabcolsep}{8pt}
\begin{tabular}{lrr}
\toprule
Method & Accuracy (\%) & Correct / Total \\
\midrule
Full attention & 27.95 & 83 / 297 \\
FreeKV & 27.95 & 83 / 297 \\
ShadowKV & 27.61 & 82 / 297 \\
StrideKV ($s=2$) & 27.27 & 81 / 297 \\
\bottomrule
\end{tabular}
\end{table}
\subsection{Throughput evaluation}
\label{sec:throughput_evaluation}
\begin{figure}[!t]
\centering
\begin{minipage}{0.98\linewidth}
\input{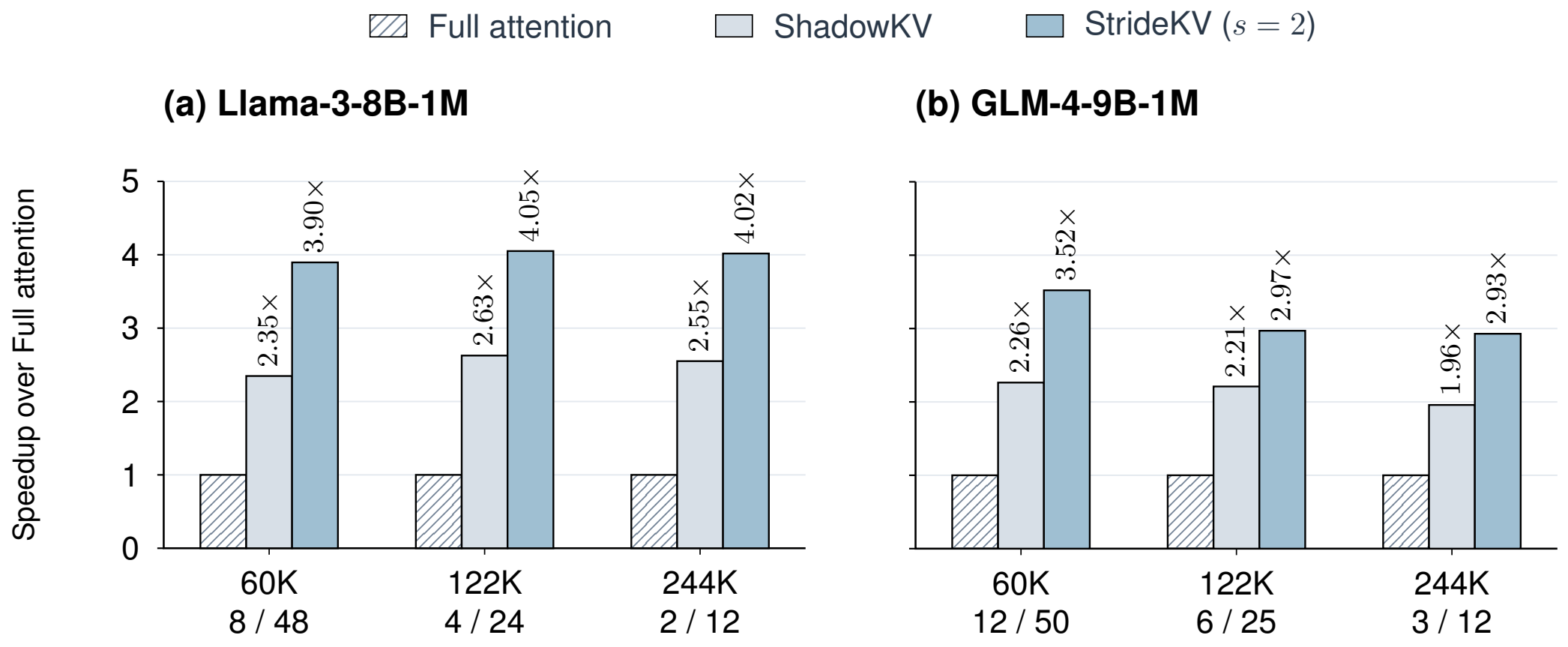}
\end{minipage}
\vspace{-2mm}
\caption{\textbf{Decoding speedup over full attention on an A100 GPU.} Each method uses the largest batch size that fits in GPU memory; the numbers below each context length give the batch size for full attention / ShadowKV and StrideKV, which share the same batch size. Bar heights and labels give speedups over full attention. At the same batch size, StrideKV ($s=2$) improves throughput over ShadowKV by 34.4--66.0\%.}
\label{fig:throughput_main}
\end{figure}

We evaluate decoding throughput, measured in tokens per second, on a single A100 GPU using Llama-3-8B-1M and GLM-4-9B-1M at context lengths of 60K, 122K, and 244K. Each method uses the largest batch size that fits in GPU memory; because CPU offloading bounds the GPU-resident KV working set, ShadowKV and StrideKV support larger batches than full attention (Figure~\ref{fig:throughput_main}).

As shown in Figure~\ref{fig:throughput_main}, StrideKV achieves the highest throughput among the three methods in all six configurations, reaching $2.93$--$4.05\times$ the throughput of full attention. At the three context lengths, StrideKV achieves 627.88, 326.74, and 162.12 tokens/s on Llama-3-8B-1M, and 848.21, 361.04, and 178.16 tokens/s on GLM-4-9B-1M, respectively. These gains reflect the combined effects of sparse computation, larger feasible batches, and reduced historical KV retrieval costs through periodic reuse.

Compared with ShadowKV at the same batch sizes, StrideKV further improves throughput by 34.4--66.0\% across both models and all three context lengths, showing that reducing retrieval frequency improves decoding throughput on top of an existing KV-offload method.

\subsection{Controlled comparison with prior reuse schedules}
\label{sec:reuse_comparison}
To isolate the effect of the retrieval schedule from KV representations and attention kernels, we compare \method\ ($s=2$) against adaptations of three prior temporal-reuse methods---LServe \citep{yang2025lserve}, TokenSelect \citep{wu2025tokenselect}, and RefreshKV \citep{xu2025refreshkv}---implemented on the same ShadowKV backend (keeping the selector, kernels, and retrieval budget fixed; the LServe variant applies its periodic page-selection rule with ShadowKV's attention kernels), as well as against ShadowKV and the full FreeKV system \citep{liu2026freekv}. Following Table~\ref{tab:main_eval_settings}, 128K RULER accuracy uses a 2,048-token retrieval budget, and 60K decoding throughput at $B=48$ uses a 1,024-token retrieval budget on Llama-3-8B-1M on a single 80\,GB A100 GPU. Table~\ref{tab:reuse_comparison} summarizes the results.

\begin{table}[!htbp]
\centering\small
\caption{\textbf{Controlled comparison with prior reuse schedules and FreeKV on Llama-3-8B-1M.} LServe, TokenSelect, RefreshKV, ShadowKV, and StrideKV ($s=2$) share the same ShadowKV backend; FreeKV denotes the full CPU-offloaded system. Following Table~\ref{tab:main_eval_settings}, 128K RULER accuracy uses a 2,048-token retrieval budget and 60K decoding throughput ($B=48$) uses a 1,024-token retrieval budget. Per-task 128K RULER scores for the same-backend schedules appear in Table~\ref{tab:reuse_per_task} (Appendix~\ref{app:reuse_per_task}), and for FreeKV in Table~\ref{tab:ruler_accuracy}.}
\label{tab:reuse_comparison}
\setlength{\tabcolsep}{5pt}
\begin{tabular}{lrr}
\toprule
Method & 128K RULER Avg. (\%) & 60K Throughput at $B=48$ (tokens/s) \\
\midrule
LServe \citep{yang2025lserve} & 84.19 & 67.88 \\
TokenSelect \citep{wu2025tokenselect} & 84.97 & 23.98 \\
RefreshKV \citep{xu2025refreshkv} & 83.91 & 139.50 \\
FreeKV \citep{liu2026freekv} & 78.37 & 102.98 \\
ShadowKV \citep{sun2025shadowkv} & 85.76 & 378.33 \\
\textbf{StrideKV ($s=2$)} & \textbf{86.05} & \textbf{627.88} \\
\bottomrule
\end{tabular}
\end{table}

Although the three prior reuse variants stay within 1.06 percentage points of each other in 128K RULER mean accuracy (83.91--84.97\%), their 60K decoding throughput at $B=48$ varies by up to $5.82\times$ (23.98--139.50\,tokens/s), reflecting differences in cross-request synchronization and intra-layer head dependencies under large CPU-offloaded batches. Against FreeKV---where at least one KV head in the batch triggers a correction in 93.0\% of eligible layer--steps at $B=48$---\method\ ($s=2$) achieves $+7.68$ percentage points higher mean accuracy (86.05\% vs.\ 78.37\%) and $6.10\times$ the decoding throughput (627.88 vs.\ 102.98\,tokens/s). Overall, \method\ ($s=2$) attains both the highest accuracy and $4.5$--$26.2\times$ higher batched decoding throughput than all four prior reuse approaches.
\FloatBarrier
\subsection{Ablation: effect of stride}
\label{sec:accuracy_ablation}

\begin{figure}[!t]
\centering
\begin{minipage}{0.98\linewidth}
\input{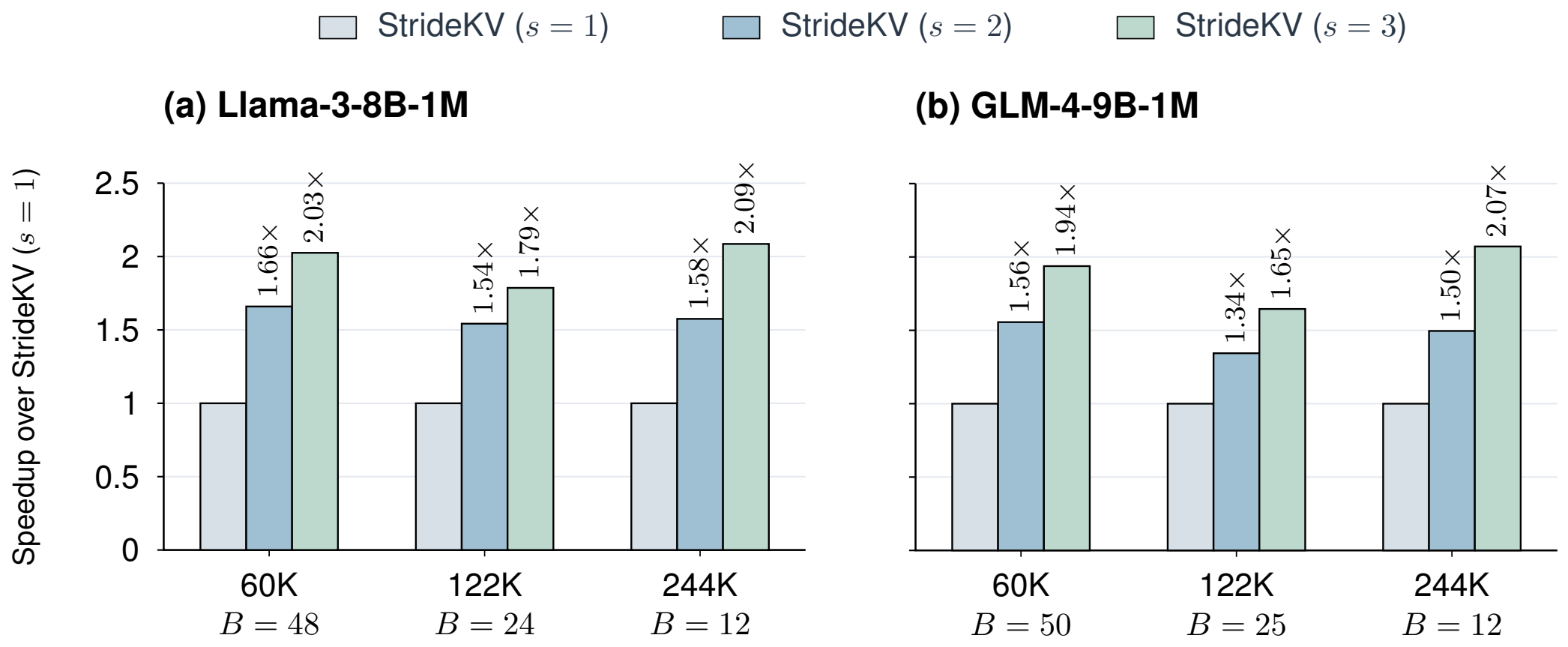}
\end{minipage}
\vspace{-2mm}
\caption{\textbf{Effect of stride on throughput.} Bar heights and labels show throughput relative to StrideKV ($s=1$), within each model--context configuration. The horizontal axis gives context length; $B$ beneath each group is the batch size shared by all three strides.}
\label{fig:throughput_ablation}
\end{figure}

We compare $s=1,2,3$ to examine how the historical KV reuse interval affects accuracy and throughput. The reference $s=1$ corresponds to ShadowKV, which retrieves at every step; $s=2$ and $s=3$ perform selection and loading every two and three decoding steps, respectively, reusing the existing working set in between. Table~\ref{tab:stride_accuracy} reports 128K RULER accuracy across the three native 128K+ models (Llama-3-8B-1M, GLM-4-9B-1M, and Llama-3.1-8B), while Figure~\ref{fig:throughput_ablation} reports throughput for two models at three context lengths. Within each model--context configuration, batch size is held fixed and throughput is normalized to its own $s=1$ reference.

\begin{table}[!t]
\centering
\caption{\textbf{Effect of stride on 128K RULER accuracy across the three native 128K+ models.} $s=1$ is the ShadowKV reference. Changes are percentage points relative to $s=1$.}
\label{tab:stride_accuracy}
\footnotesize
\begin{tabular}{lrrrrr}
\toprule
Model & $s=1$ & $s=2$ & $\Delta_2$ & $s=3$ & $\Delta_3$\\
\midrule
Llama-3-8B-1M & 85.76 & 86.05 & +0.29 & 85.20 & -0.56\\
GLM-4-9B-1M & 86.18 & 85.38 & -0.80 & 84.73 & -1.45\\
Llama-3.1-8B & 81.94 & 80.50 & -1.44 & 79.73 & -2.21\\
\bottomrule
\end{tabular}
\end{table}

Taken together, Table~\ref{tab:stride_accuracy} and Figure~\ref{fig:throughput_ablation} show that $s=2$ already provides substantial throughput gains with a small change in accuracy. Across the six throughput configurations, $s=2$ achieves $1.34$--$1.66\times$ the throughput of $s=1$, while the mean score across these three native 128K+ models decreases by only $0.65$ percentage points (consistent with the $0.60$-point four-model mean in Table~\ref{tab:ruler_accuracy}). Short-term reuse therefore reduces historical KV selection and loading costs while retaining task performance close to that of per-step retrieval.
Increasing the stride to $s=3$ further raises throughput in all six configurations, reaching $1.65$--$2.09\times$ the $s=1$ reference and improving by another 15.8--38.5\% over $s=2$. The mean accuracy decrease across the three models is $1.41$ percentage points relative to $s=1$, with each model scoring 0.65--0.85 points below its $s=2$ result. A longer reuse interval thus offers further throughput gains, and the stride provides a simple, direct control over the accuracy--throughput tradeoff. We use $s=2$ by default to obtain substantial speedups while retaining high accuracy; $s=3$ offers an alternative for applications that place greater emphasis on throughput. Figure~\ref{fig:accuracy_throughput_tradeoff} (Appendix~\ref{app:accuracy_throughput_tradeoff}) summarizes this accuracy--throughput tradeoff jointly across the two shared models and six throughput configurations.
\section{Conclusion}
We study the systems cost of historical KV retrieval and adaptive reuse in synchronous batched long-context decoding with CPU offloading. Profiling at 60K context shows that retrieval dominates up to 77.1\% of the decoding critical path, while request-dependent adaptive schemes suffer from two large-batch bottlenecks: distinct requests amplify batch-level correction frequency (up to 83.5\% in ShadowKV-Adaptive and 88.97\% in FreeKV), and speculative recall overlap with model computation collapses from 71.50\% to 3.60\% in FreeKV. Meanwhile, neighboring queries select substantially overlapping KV working sets, enabling short-term reuse with minimal prediction discrepancy. We therefore introduce \method, which selects and loads historical KV entries at fixed intervals on a schedule shared across the entire batch and reuses the GPU-resident working set in between. On an A100 GPU, \method\ ($s=2$) improves decoding throughput by 34.4--66.0\% over ShadowKV across 60K--244K contexts, achieves $4.5$--$26.2\times$ higher batched throughput than controlled adaptations of LServe, TokenSelect, RefreshKV, and FreeKV at 60K ($B=48$), and maintains accuracy close to ShadowKV across four models on 128K RULER and on LongBench v2. These results demonstrate that simple batch-synchronized periodic reuse is a simple and effective schedule for CPU-offloaded long-context decoding.

\section*{Acknowledgments}
This research was supported in part with Cloud TPUs from Google's TPU Research Cloud (TRC).
\bibliography{references}
\bibliographystyle{iclr2027_conference}

\clearpage
\appendix
\section{Additional Experimental Protocols and Results}
\label{app:protocol}

\subsection{Adaptive predicate and execution}
\label{app:adaptive}
For each layer and request, let $q_{t,g}$ be the current post-rotation query of query head $g$. The model has 32 query heads grouped into 8 KV heads, with four query heads $\mathcal G(h)$ sharing each KV head. The adaptive correction predicate is
\begin{equation}
 M_{i,t,\ell,h}=
 \mathbb 1\left\{
 \frac{1}{|\mathcal G(h)|}\sum_{g\in\mathcal G(h)}
 \operatorname{cos}(q_{i,t,\ell,g},q_{i,t-1,\ell,g})<\gamma
 \right\}.
\end{equation}
The first step always initializes the working set. Similarities are evaluated in float32 and the comparison is strict. The correction mask is determined by averaging cosine similarity across each query-head group rather than thresholding individual query heads. A larger $\gamma$ makes this predicate more likely to request a correction for the same queries.

The optimized device path selects history every layer-step. Before attention, masked correction updates the affected heads from the current selection. After attention, complementary speculation updates the remaining heads on a separate stream. The next use of that layer's cache waits on the recorded dependency event. GPU-resident masks avoid a per-step host \texttt{any().item()} decision. CUDA graphs and persistent buffers reduce launch and allocation overhead, though conditional graph replays still incur non-zero dispatch cost. Cache-hit matching can also avoid missing-entry reconstruction and CPU-to-GPU loading.

These semantics differ from reusing the same selection indefinitely until a threshold is crossed. In particular, the previous query is updated every step because complementary speculation prepares the current selection for the next step. A true-skip selection cache, such as TokenSelect, requires its own comparison and update semantics; using a simple host-side branch instead of GPU-resident masks would conflate scheduling policy with synchronization overhead. Note that ShadowKV-Adaptive retains ShadowKV's representation and is distinct from the full FreeKV system.

\subsection{Matched batch-composition protocol}
\label{app:batch_composition}
The controlled throughput measurements use Llama-3-8B-Instruct-Gradient-1048k in BF16 on an NVIDIA A100, with context 15,360, retrieval budget 2,048, rank 160, chunk size 8, and seed 42. We compare unchanged per-step ShadowKV, ShadowKV-Adaptive with $\gamma=0.8$, and synchronized fixed $s=2$. The predicate and correction/speculation semantics are unchanged across batch sizes (Appendix~\ref{app:adaptive}).

Each $B\in\{1,2,4,8,16,32\}$ is measured in a separate, sequentially launched process with a fresh model load and prefill. Within that process, one $B=32$ prefill supplies a bank of request-dependent states that is restored into independent, physically $B$-sized cache slots. The three methods start from the same restored state and consume the same shared reference token prefixes. Initial-state matching is within each process; fresh prefills need not be bitwise identical across processes. Distinct batches partition the same 32 RULER QA2 requests into $32/B$ groups. Replicated batches contain $B$ copies of one request and rotate over all 32 requests. The two compositions are interleaved, and every base request has equal coverage within each composition. At $B=1$, the compositions share the same measured records. There are 223 physical groups in total.

Each policy has one uninstrumented timing window per group, following eight warmup steps and covering 50 decoding steps with a final asynchronous drain. Method order rotates across groups. Model loading, prefill, restoration, graph construction, and warmup are excluded. Throughput is total physical generated tokens divided by total measured wall time; each gain uses the baseline at the same batch size and composition. We verify input and prefix identity, cache restoration, independent physical slot allocation, and replay counts across all 669 timing windows, retaining every run without outlier filtering. There is one independent process per batch size, rather than repeated processes at each batch size; we do not report confidence intervals.

Correction frequencies in Figure~\ref{fig:correction_rates}(a) and Table~\ref{tab:correction} come from a separate experiment with the same requests and reference prefixes. That experiment restores one shared prefill bank across batch sizes and records masks in dedicated replays. Its cross-composition mask-agreement checks apply to those correction records; the independent-process throughput runs do not record correction masks.

\subsection{Correction counts and denominators}
\label{app:correction}
Each unique request contributes 50 post-warmup steps, 32 layers, and 8 KV heads. The unique-request denominator is $32\cdot50\cdot32=51{,}200$, and the corresponding KV-head denominator is 409,600. Replicated runs repeat these requests in $B$ slots; the reported request/head frequencies weight the base requests equally. Distinct batches have $(32/B)\cdot50\cdot32$ layer-step sites; replicated batches have $32\cdot50\cdot32$ sites. Table~\ref{tab:correction} reports the measured rates and unique-request counts.

\begin{table}[!t]
\centering\small
\caption{\textbf{Correction events in the batch-composition sweep.} Rep. and Dist. denote replicated and distinct requests. Request and KV-head counts include each base request once. Corresponding masks match across compositions at every fixed $B$. Initialization and warmup are excluded.}
\label{tab:correction}
\setlength{\tabcolsep}{5pt}
\begin{tabular}{rrrrrrr}
\toprule
& \multicolumn{2}{c}{Batch-any (\%)} & \multicolumn{2}{c}{Request corrections} & \multicolumn{2}{c}{KV-head corrections}\\
\cmidrule(lr){2-3}\cmidrule(lr){4-5}\cmidrule(lr){6-7}
$B$ & Rep. & Dist. & Count & Rate (\%) & Count & Rate (\%)\\
\midrule
1 & 13.98 & 13.98 & 7160 & 13.98 & 13071 & 3.19\\
2 & 13.98 & 23.79 & 7157 & 13.98 & 13051 & 3.19\\
4 & 13.98 & 37.91 & 7156 & 13.98 & 13043 & 3.18\\
8 & 13.98 & 55.16 & 7158 & 13.98 & 13060 & 3.19\\
16 & 13.98 & 71.34 & 7158 & 13.98 & 13060 & 3.19\\
32 & 13.98 & 83.50 & 7156 & 13.98 & 13051 & 3.19\\
\bottomrule
\end{tabular}
\end{table}

At each fixed $B$, comparing each replicated request with its counterpart in a distinct batch gives zero differences across 51,200 request-level and 409,600 KV-head-level decisions. Replica slots also agree within every replicated group. At $B=1$, both compositions share the same underlying measurements. Small count variations across physical batch sizes are preserved, as this check verifies cross-composition agreement at each fixed $B$ rather than bitwise equality across different batch sizes.

\subsection{Prediction-fidelity protocol}
\label{app:fidelity}
The fidelity comparison in Section~\ref{sec:quality_results} uses 32 RULER QA2 requests at physical batch size $B=4$, a context length of 15,360 tokens, a retrieval budget of 2,048, and 58 decoding steps. All settings start from the same prefill snapshot and consume the same reference-generated token prefix; their hidden states and newly generated KV states continue to evolve along that prefix. We exclude positions after the end-of-sequence token and average within each request before averaging across requests. KL denotes $\mathrm{KL}(p_{\rm ref}\Vert p_{\rm policy})$ in nats.

\paragraph{Free-running generation and onset of divergence.}
To evaluate whether reuse errors accumulate under autoregressive feedback, we also compare ShadowKV ($s=1$) and \method\ ($s=2$) under free-running greedy generation (where each policy conditions on its own generated tokens rather than a shared prefix) on the same 32 QA2 requests ($B=4$, 15,360-token inputs, 2,048-token retrieval budget, up to 58 decoding steps after the first prefill token). In the corresponding shared-prefix replay, top-1 agreement is 99.35\% (1,844/1,856 pooled predictions, differing by one token from Table~\ref{tab:prediction_fidelity}'s 99.41\% across separate runs); among the 11 requests that diverge, the first disagreement occurs between step 7 and step 52 (median step 33, with 4/32 within the first quarter). Under free-running generation, complete token sequences match identically on 21/32 requests (65.62\%), while the remaining 11 requests diverge at the same first step as in the shared-prefix replay. Table~\ref{tab:free_running} reports token agreement and cumulative diverged requests across decode-step windows. Despite these 11 sequence-level differences, QA2 task scoring yields 21/32 correct answers for ShadowKV and 22/32 for \method\ ($s=2$), with identical task scores on 31/32 requests.

\begin{table}[!t]
\centering\small
\caption{\textbf{Shared-prefix vs.\ free-running token agreement across decode-step windows.} Evaluated on the 32 QA2 requests from Table~\ref{tab:prediction_fidelity} (Llama-3-8B-1M, 15,360-token context, budget 2,048, greedy decoding at $B=4$, up to 58 steps) comparing \method\ ($s=2$) against ShadowKV ($s=1$).}
\label{tab:free_running}
\setlength{\tabcolsep}{6pt}
\begin{tabular}{lrrr}
\toprule
Decode steps & Shared-prefix & Free-running & Cumulative free-running \\
 & agreement (\%) & agreement (\%) & diverged requests \\
\midrule
1--10 & 99.06 & 97.50 & 3 / 32 \\
11--20 & 99.69 & 88.75 & 4 / 32 \\
21--40 & 99.53 & 85.31 & 7 / 32 \\
41--58 & 99.13 & 75.69 & 11 / 32 \\
\bottomrule
\end{tabular}
\end{table}

\subsection{Paired throughput values}
\label{app:paired_throughput}
\begin{figure}[!t]
\centering
{\sffamily\footnotesize\bfseries StrideKV ($s=2$)\par}
\smallskip
\includegraphics[width=0.74\linewidth]{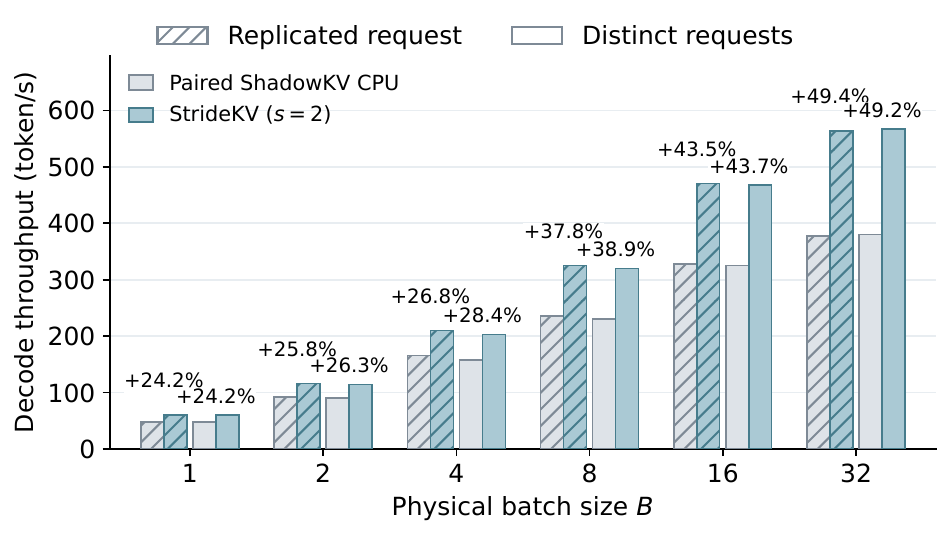}
\vspace{-5mm}
\caption{\textbf{Fixed-stride throughput with replicated and distinct requests.} StrideKV ($s=2$) and the paired ShadowKV baseline on an A100, with context 15,360 and retrieval budget 2,048. Hatched bars denote replicated requests; solid bars denote distinct requests. Labels give percentage gains over the baseline at the same batch size and composition.}
\label{fig:fixed_batch_throughput}
\end{figure}

Table~\ref{tab:throughput} gives the values underlying Figures~\ref{fig:correction_rates}(b) and~\ref{fig:fixed_batch_throughput}. Gains use unrounded timings and may differ slightly from ratios of the rounded tokens/s values below.
\begin{table}[!t]
\centering\small
\caption{\textbf{Paired throughput by batch composition.} All throughput values are tokens/s. Each batch size uses an independent process; gains are relative to ShadowKV in the same row. At $B=1$, both labels refer to the same measurements.}
\label{tab:throughput}
\setlength{\tabcolsep}{5pt}
\begin{tabular}{rlrrrrr}
\toprule
$B$ & Composition & ShadowKV & ShadowKV-Adaptive & Gain (\%) & Fixed $s=2$ & Gain (\%)\\
\midrule
1 & Both & 48.11 & 56.44 & +17.31 & 59.77 & +24.22\\
2 & Replicated & 92.12 & 106.48 & +15.59 & 115.85 & +25.76\\
2 & Distinct & 90.10 & 101.83 & +13.02 & 113.75 & +26.26\\
4 & Replicated & 165.48 & 187.34 & +13.21 & 209.76 & +26.76\\
4 & Distinct & 158.05 & 171.54 & +8.54 & 202.95 & +28.41\\
8 & Replicated & 235.66 & 276.99 & +17.54 & 324.80 & +37.83\\
8 & Distinct & 230.54 & 250.18 & +8.52 & 320.26 & +38.92\\
16 & Replicated & 327.86 & 336.34 & +2.59 & 470.32 & +43.45\\
16 & Distinct & 325.38 & 316.16 & -2.83 & 467.73 & +43.75\\
32 & Replicated & 377.23 & 380.95 & +0.98 & 563.56 & +49.39\\
32 & Distinct & 379.91 & 367.97 & -3.14 & 566.99 & +49.25\\
\bottomrule
\end{tabular}
\end{table}

\paragraph{Measured benefit across batch sizes.}
\label{sec:fixed_batch_throughput}
We evaluate \method\ with $s=2$ against per-step ShadowKV at each batch size and composition, using the same experimental setup as Section~\ref{sec:batch_throughput}.

Figure~\ref{fig:fixed_batch_throughput} shows increasing gains across all six tested batch sizes for both compositions. With distinct requests, the improvement is 24.22\% at $B=1$ and 49.25\% at $B=32$; replicated requests reach 49.39\% at $B=32$. Fixed reuse also outperforms ShadowKV-Adaptive at every tested $B$ and composition. Its closely matched gains across compositions show that periodic reuse remains effective when batches contain different requests. These results support reducing retrieval frequency on a shared schedule; they do not require identical correction decisions across requests. Full throughput values appear in Table~\ref{tab:throughput}.

\subsection{Main experimental setup}
\label{app:main_setup}

We evaluate 128K RULER accuracy on four models---\href{https://huggingface.co/gradientai/Llama-3-8B-Instruct-Gradient-1048k}{Llama-3-8B-1M}, \href{https://huggingface.co/THUDM/glm-4-9b-chat-1m}{GLM-4-9B-1M}, \href{https://huggingface.co/meta-llama/Meta-Llama-3.1-8B-Instruct}{Llama-3.1-8B}, and \href{https://huggingface.co/Qwen/Qwen2-7B-Instruct}{Qwen2-7B-Instruct} (extended from 32K to 128K via $4\times$ YaRN \citep{peng2024yarn})---LongBench v2 accuracy on Llama-3-8B-1M, and multi-length throughput on Llama-3-8B-1M and GLM-4-9B-1M. ShadowKV and StrideKV follow ShadowKV's evaluation configuration \mbox{\citep{sun2025shadowkv}}: BF16 precision, key-compression rank 160, and 8-token chunks. Table~\ref{tab:main_eval_settings} summarizes their main settings. StrideKV uses $s=2$ by default; the stride ablation in Section~\ref{sec:accuracy_ablation} varies $s\in\{1,2,3\}$ on the three native 128K+ models, with ShadowKV serving as the $s=1$ reference. For the controlled reuse comparison in Section~\ref{sec:reuse_comparison}, LServe, TokenSelect, and RefreshKV are adapted onto the same ShadowKV backend under the same retrieval budgets (2,048 tokens for 128K RULER accuracy and 1,024 tokens for 60K throughput at $B=48$).

\begin{table}[!htbp]
\centering\small
\caption{\textbf{Main evaluation settings for ShadowKV and StrideKV.} Throughput context lengths and retrieval budgets correspond in the listed order.}
\label{tab:main_eval_settings}
\begingroup
\setlength{\tabcolsep}{4pt}
\renewcommand{\arraystretch}{1.08}
\begin{tabular}{@{}p{.18\linewidth}p{.36\linewidth}p{.41\linewidth}@{}}
\toprule
Setting & Accuracy & Throughput\\
\midrule
Input data & Ten 128K RULER tasks (96 examples/task); LongBench v2 (297/503 non-truncated examples, Llama-3-8B-1M) & Distinct QA2 examples from the 256K dataset\\
Context length & 131,072 tokens (128K) for RULER; full prompt up to limit for LongBench v2 & 61,440 / 124,928 / 249,856 tokens (60K / 122K / 244K)\\
Retrieval budget & 2,048 tokens & 1,024 / 2,048 / 4,096 tokens\\
\bottomrule
\end{tabular}
\endgroup
\end{table}

\paragraph{FreeKV configuration.}
The FreeKV 128K RULER accuracy evaluation uses 96 examples per task with greedy decoding and seed 42. Its dynamic budget is 2,048 tokens, supplemented by 128 sink and 128 recent tokens (total attended capacity 2,304), with 32-token pages, Quest page summaries, the \texttt{avgSM} GQA policy, two speculative retrieval steps, threshold $\gamma=0.8$, and \texttt{avg} correction grouping; the initial layer is excluded from sparse retrieval. For FreeKV throughput profiling and batched decoding (Section~\ref{sec:batch_throughput} and Section~\ref{sec:reuse_comparison}), we use FreeKV's fused CUDA Quest scorer (\texttt{avgS} aggregation) with asynchronous \texttt{zero\_copy} pinned-CPU recall (1,024-token dynamic budget at 60K in Table~\ref{tab:reuse_comparison}, and 2,048-token budget in the 60K CUDA trace of Table~\ref{tab:freekv_profile} to match Figure~\ref{fig:cost_events}).
 \clearpage
\section{Execution and Scheduling Illustrations}
\label{app:stridekv_execution_schedule}

\begin{figure}[!htbp]
\centering
\begin{minipage}[t]{.49\linewidth}
\vspace{0pt}
\centering
{\sffamily\small\bfseries (a) Per-token computation\par}
\smallskip
\includegraphics[width=\linewidth]{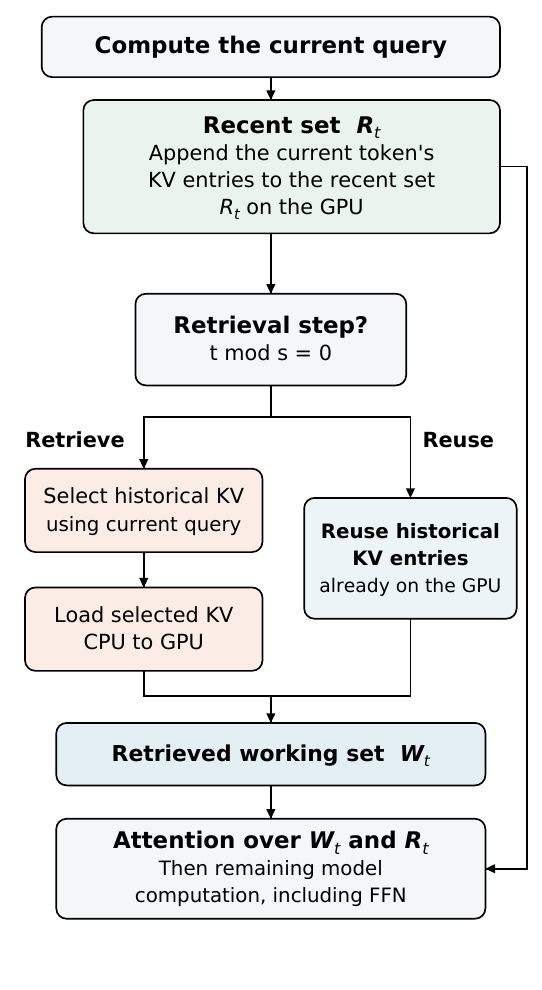}
\end{minipage}\hfill
\begin{minipage}[t]{.49\linewidth}
\vspace{0pt}
\centering
{\sffamily\small\bfseries (b) Shared retrieval scheduling\par}
\smallskip
\includegraphics[width=\linewidth]{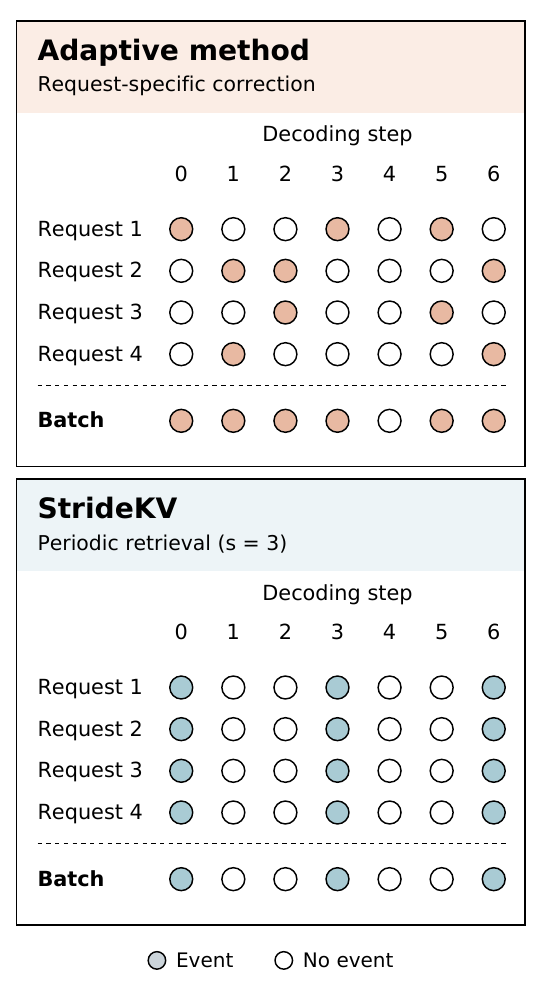}
\end{minipage}
\caption{\textbf{Per-token execution and shared retrieval scheduling.} (a) Each step computes the current query and appends the current token's KV entries to the recent set $\mathcal R_t$. The shared schedule determines whether to update the retrieved working set $\mathcal W_t$ through selection and CPU-to-GPU loading or reuse its existing entries. Attention uses both sets, followed by the remaining model computation, including the FFN. (b) Illustrative schedules at one attention layer. The adaptive method has request-specific correction events, whereas StrideKV synchronizes historical retrieval every three steps. Filled circles indicate these events; open circles indicate their absence. The Batch row marks steps with at least one request event.}
\label{fig:stridekv_execution_schedule}
\end{figure}

\FloatBarrier
\Needspace{0.46\textheight}
\section{Accuracy--Throughput Tradeoff}
\label{app:accuracy_throughput_tradeoff}

\begin{figure}[!htbp]
\centering
\includegraphics[width=0.80\linewidth]{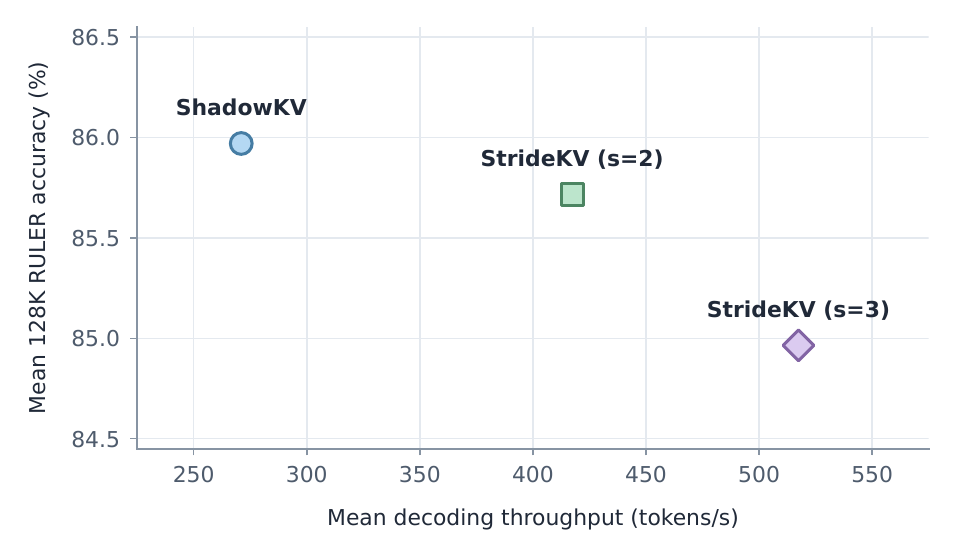}
\caption{\textbf{Accuracy--throughput tradeoff for periodic KV retrieval.} Each point represents ShadowKV ($s=1$) or StrideKV ($s=2$ or $s=3$). Both axes use Llama-3-8B-1M and GLM-4-9B-1M. The horizontal axis gives the mean absolute decoding throughput, with equal weight on each of the six model--context configurations at 60K, 122K, and 244K. The vertical axis gives the mean 128K RULER accuracy, with equal weight on each model. The compared methods share the same batch size within each throughput configuration.}
\label{fig:accuracy_throughput_tradeoff}
\end{figure}

Figure~\ref{fig:accuracy_throughput_tradeoff} combines the 128K RULER accuracy in Table~\ref{tab:stride_accuracy} with the absolute decoding throughput underlying Figure~\ref{fig:throughput_ablation}. Compared with ShadowKV, StrideKV ($s=2$) increases mean decoding throughput by 54.0\% while mean accuracy decreases by 0.255 percentage points. Increasing the stride to $s=3$ raises mean throughput by a further 24.0\% and lowers mean accuracy by an additional 0.750 percentage points.

\FloatBarrier
\section{Per-Task Accuracy for Controlled Reuse Comparisons}
\label{app:reuse_per_task}

Table~\ref{tab:reuse_per_task} reports per-task 128K RULER scores on Llama-3-8B-1M for the controlled same-backend comparison summarized in Table~\ref{tab:reuse_comparison} (Section~\ref{sec:reuse_comparison}), keeping the selector, 2,048-token retrieval budget, and kernels fixed across all five methods. (Per-task 128K RULER scores for FreeKV appear in Table~\ref{tab:ruler_accuracy}.)

\begin{table}[!htbp]
\centering
\caption{\textbf{Per-task 128K RULER accuracy (\%) for controlled same-backend reuse schedules on Llama-3-8B-1M.} All five methods share the same ShadowKV backend and 2,048-token retrieval budget.}
\label{tab:reuse_per_task}
\begingroup
\footnotesize
\setlength{\tabcolsep}{2.2pt}
\renewcommand{\arraystretch}{1.04}
\begin{tabular}{@{}l*{11}{r}@{}}
\toprule
Method & S1 & S2 & MK1 & MK2 & MQ & MV & QA-1 & QA-2 & VT & FWE & Avg.\\
\midrule
LServe & 100.00 & 100.00 & 100.00 & 91.67 & 92.97 & 91.67 & 69.79 & 50.00 & 78.75 & 67.01 & 84.19\\
TokenSelect & 100.00 & 100.00 & 100.00 & 95.83 & 97.66 & 93.75 & 69.79 & 48.96 & 75.63 & 68.06 & 84.97\\
RefreshKV & 100.00 & 100.00 & 100.00 & 87.50 & 85.94 & 93.49 & 71.88 & 52.08 & 79.17 & 69.10 & 83.91\\
ShadowKV & 100.00 & 100.00 & 100.00 & 97.92 & 98.70 & 93.23 & 69.79 & 51.04 & 76.04 & 70.83 & 85.76\\
StrideKV ($s=2$) & 100.00 & 100.00 & 100.00 & 96.88 & 97.66 & 92.19 & 70.83 & 52.08 & 75.83 & 75.00 & 86.05\\
\bottomrule
\end{tabular}
\endgroup
\end{table}
\end{document}